\documentclass[sigconf,nonacm]{acmart}
\begin{document}
\title{Which Read Supplied That Reply? Auditing Shared and Cached MCP Work}
\author{Jie Pan}
\email{jiepanilli@gmail.com}
\author{Weicheng Wang}
\email{weichengw95@gmail.com}
\authornote{Corresponding author.}
\begin{abstract}
An assistant asks a tool for a report. The reply is correct, but it does not say whether the tool read the file, joined another request already reading it, or reused an older result. Those are different answers to an audit question. We separate the request that started the work, the call that performed it, and the requests that received the result. We measure what published MCP applications and tracing tools record about these roles, checking their answers against independent records of tool calls, file opens, cache writes, and deliveries. Native tracing recovered delegation when the required spans were retained. A stock cache flag distinguished later hits but grouped a caller that shared pending work with the caller that started it. In ten FastMCP runs, application-provided producer references survived the native cache path; complete write history also identified the tested fills. Existing provenance and workflow systems provided additional positive controls. These results identify which records can answer which audit questions, without treating missing information as a failed or unauthorized operation.
\end{abstract}
\maketitle
\hypersetup{pdfsubject={Private review copy}}
\section{Introduction}

Two assistants ask for the same report at nearly the same time. Both get the expected answer. A third asks later and receives identical text. The replies establish what the assistants received. They do not settle what the tool did. It might have read a file separately for each of the first two calls, or read it once and shared the result. The last caller might have received an earlier result without a new read. An auditor investigating a particular access needs to know which request led to the read and which requests actually received its result. This distinction matters even when every operation is allowed and the replies are correct.

The Model Context Protocol (MCP) makes calls and replies visible at a tool boundary. A host can record that it asked for a particular report and received a response. A proxy can forward the request; a middleware cache can return a result before forwarding happens. An operating system observer sees another boundary: it can see the process open a file, but the open does not by itself name an MCP caller. A trace can connect the forwarding chain. That is already a useful answer, but the request that caused the read need not be the only request that got its result. Likewise, a successful call in a trace is not necessarily a fresh physical read. Neither equal text nor a common lookup key identifies a particular earlier execution.

These problems are not new to MCP. Distributed tracing propagates context across calls, span links can represent relationships beyond one parent, and established workflow systems can record exactly which earlier job provided a cached answer. The question is what a user of a released MCP stack can establish from the records it actually emits, including supported configuration rather than deliberately incomplete instrumentation. A record might answer the investigator's question directly, permit a correct inference with additional history, or leave the answer unknown. Those are different outcomes. We study them without treating an unsupported role as a wrong label or a failure to record data as a policy violation.

In this paper, we make three contributions.

\begin{enumerate}
\item We define a workload and independent evidence for a specific audit task: connect a reply to the work that supplied it, and distinguish the caller that started the work from the executor and the recipients. The cases include two independent reads with equal results, in-flight sharing, and later reuse after a newer fill. We verify actual request identities and deliveries; matching output bytes is not a reference label.
\item We evaluate existing implementations on this task. These include native OpenTelemetry in the MCP SDK and FastMCP, the released Academic Tools MCP server, and the non-MCP positive controls Flowcept and Cromwell. Standard tracing already recovered ordinary delegation when the necessary spans survived. In native Academic Tools runs, the stock flag distinguished persisted hits but did not distinguish the pending follower from the caller that started the work. We credit exact producer inference whenever the available history suffices.
\item We measure the difference between carrying an origin reference and reconstructing one. Across ten fresh FastMCP runs, a complete successful write history identified every verified cache fill, including when the later reply had no origin field. The released cache also preserved a supported application-supplied reference without changing the verified reply contents. For delegation, retaining the ancestors of selected spans preserved all tested paths with a smaller record than the wider capture. The study reports these choices and their limits, not a universal compact format.
\end{enumerate}
In the tested workloads, this distinction changes which tool call an operator would review. If a cached result needs to be invalidated, its producer identifies the fill to inspect; a list of successful replies does not identify which stored work they used. The experiment does not establish a policy violation. It establishes when particular records support that operational decision.

\section{Background and Related Work}

\subsection{MCP calls and physical work}

A host issues a JSON-RPC \texttt{tools/call}, and a server returns a result. The request ID identifies the request within its connection. Another connection may reuse the same numeric ID. A caller can forward the work through one or more MCP hops. Each hop has its own native identifier. We therefore join IDs by connection, type, and value, not by numeric equality across hops. This qualification matters in FastMCP, whose framework context in the tested release presents the request ID as a string. For the integer-only calls in our study, we check the original received type and the framework conversion before using the wrapper. We evaluated a fixed integer-only request population to make both hops unambiguous. We make no statement about mixed integer and string dispatch.

A physical operation, in the experiments where we observe the kernel, is one selected successful read-only \texttt{openat} with its independently observed descriptor lifecycle. It is not necessarily an entire tool execution. A request can issue more than one open; more than one request can get the result of a single execution; a cached reply may not issue any open. Academic Tools uses a mock HTTP transport for a synthetic upstream and a separately witnessed guest-local artifact store. Its unit of backend work is a fetch occurrence and the artifact it actually committed, not a file open observed by Tracee. We do not combine these units into one detector coverage rate.

\subsection{Tracing, provenance, and caching}

Distributed tracing has long followed requests through layers. X-Trace propagates task identifiers across application and network protocols~\cite{xtrace}. Pivot Tracing joins observations using propagated happened-before relationships~\cite{pivot}. Dapper shows how sampling can keep distributed tracing practical at scale~\cite{dapper}. Our retention comparison asks a narrower question: which records support an exact audit answer for a selected reply? CamFlow records system provenance across lower-level objects~\cite{camflow}. These mechanisms predate MCP and show why carrying context is different from assigning an operation by time. MCP SEP-414 documents the W3C context fields carried in request metadata~\cite{sep}; the TypeScript SDK demonstrates native OpenTelemetry over stdio~\cite{sdk}. OpenTelemetry supports span links, including links in messaging situations where one parent is not enough~\cite{links}. An application can emit an explicit link at delivery; that does not make the link a new tracing primitive.

AgentSight couples low-level observation with agent activity~\cite{sight}. AgentLoupe propagates kernel-resident causal labels and identifies independent link-accuracy comparisons as future work~\cite{loupe}. guardscope measures what agent runtime controls observe and explicitly separates seeing an operation from determining its originating invocation~\cite{guard}. We target a different question: exact evidence for a selected ordinary operation, including who received a result when the work was shared or reused. Tracee is the scoped event collector that we actually use~\cite{tracee}. The other kernel systems, including OpenTelemetry eBPF Instrumentation, are related work, not systems we scored for this endpoint. A TLS- or payload-dependent collection mode is outside our scope. We do not turn incompatibility into a false negative.

The W3C PROV data model distinguishes the activity that generated an output from the activity that later used it~\cite{prov}. Our tests ask which observed records let an auditor identify those particular activities. PROV-AGENT models agent tools and their inputs and outputs with Flowcept~\cite{provagent}. Its worked lineage query follows a decision to the data and tasks that produced it. We use released Flowcept and its supported offline APIs in a separate local workflow to test exact producer and recipient evidence. This is an implementation comparison, not a claim that the published applied manufacturing workflow was reproduced. Varnish's VSL exposes an object transaction identifier for a hit and relationships with backend transactions~\cite{varnish}. Cromwell call caching copies or references outputs from an earlier job~\cite{cromwell}. We run released Cromwell in its Local backend and check its explicit origin against independent storage evidence. Nextflow likewise requires a matching task hash and retained outputs to resume completed work~\cite{nextflowcache}. These examples establish useful cache and lineage mechanisms; they do not establish what a released MCP server reports about a caller that joined work still in progress.

Agent Flight Recorder uses tamper-evident event records for forensic queries about agent actions and delegation~\cite{agentflight}. Its integrity checks address whether recorded events were altered. We ask a separate question: whether the records available in a tested configuration identify which execution supplied each reply. Neither integrity nor a successful reply alone supplies that link.

FastMCP provides a documented proxy, result caching middleware, and native OpenTelemetry~\cite{fast}. Logfire supports locally configured instrumentation and uses native MCP tracing when the SDK exposes it~\cite{logfire}. Academic Tools documents coalescing concurrent requests for the same paper~\cite{academic}. Its code and author tests distinguish one pending fetch from a completed cached artifact. We test its actual tool over stdio with a controlled upstream fixture using the same seam as an author test. In the earlier controlled sharing workflow, we used the released \texttt{p-memoize} library and an authored façade~\cite{memo}. We report the two mechanisms separately. A blog or spec statement about what a cache might do does not establish how the tested requests ran.

\begin{table*}[!ht]
\centering\small\setlength{\tabcolsep}{2.7pt}
\caption{The evaluation scores only observations qualified for the named system and configuration.}\label{tab:scope}
\begin{tabular}{p{.19\textwidth}p{.32\textwidth}p{.41\textwidth}}
\toprule
Released system & What we checked & Outside the scored scope \\
\midrule
FastMCP and Logfire & Stdio delegation, actual cache hits and result metadata & Automatic producer discovery and arbitrary exporter configurations \\
Academic Tools MCP & Native shared and persisted deliveries; request spans & Live HTTP service or application-added provenance \\
Tracee & Selected successful opens in an isolated guest & Cache state or recipient identity from kernel events alone \\
Flowcept & Exact local producer and recipient roles & MCP transport and cross-process object identity \\
Cromwell & Native earlier cache-fill reference & MCP calls and pending joins \\
AgentSight, AgentLoupe, guardscope & Related work only & No compatible matched experiment run \\
\bottomrule
\end{tabular}
\end{table*}

No row in Table~\ref{tab:scope} treats a collector's documented boundary as a failed answer. The paper's application-side measurements and exact source qualifications are positive controls for distinct parts of the audit task. The instrumented local Flowcept workflow and the stock Local Cromwell workflow are adjacent evidence, not additional MCP comparators. The kernel-centered publications cannot be counted as matches without a compatible exact released capture boundary.

\section{What the Auditor Needs to Know}

\subsection{An audit answer has several parts}

We use four separately testable identities. The \textbf{initiator} is the request that caused the work instance to start. The \textbf{executor} is the downstream call that performed it. A \textbf{recipient} is a caller independently verified to have obtained that work's result. The \textbf{fill} is the successful stored result instance, which can later supply a hit; two fills may have equal contents and use the same logical cache key. Where independent evidence identifies the actual opened immutable input, we also record its \textbf{source version}. Without that evidence, a requested version is not proof of what was read.

A pending joiner and a later reader are distinct recipient roles. The former selects existing work while it is pending and receives its completed result. The latter selects work that had already finished and was stored. An audit should not count a caller that waited but never got a successful reply as a verified recipient. Neither receiving the result nor sharing a trace ID makes a recipient the initiator. In the simple case all roles can belong to one request; in the shared case they do not. We retain separate joins because they answer different questions: count the work, follow its initiating request, or find all callers that actually received it.

\begin{table*}[!ht]
\centering\small\setlength{\tabcolsep}{2.7pt}
\caption{Audit questions for one selected work instance. These are cases, not counts.}\label{tab:example}
\begin{tabular}{p{.28\textwidth}p{.29\textwidth}p{.35\textwidth}}
\toprule
Example & Underlying work & Audit fact not established by reply equality \\
\midrule
Two separate reads with equal results & Two successful downstream operations & Which reply came from each operation \\
Two callers share a pending read & One operation, two successful deliveries & Which caller started it and who else received it \\
Later call reuses a cached result & No new downstream operation for the later call & Which earlier stored result supplied this reply \\
Two earlier fills use immutable snapshots with equal bytes (adjacent workflow) & Two executions with different inputs & Which snapshot the selected execution actually read \\
\bottomrule
\end{tabular}
\end{table*}

Table~\ref{tab:example} distinguishes possible work relationships even when replies agree.

\subsection{Three evidence boundaries}

The reply boundary gives admissible native request and reply IDs, success, and whatever supported result metadata the actual tool emits. The authority of a documented field extends only to its meaning. A flag named \texttt{cached} can correctly mean “read the completed artifact from disk” even when it does not distinguish direct execution from joining a pending fetch. We do not change that definition. An operation event observed by Tracee can support a count whether or not the application exposes an exact producer. A request trace provides ancestry when the relevant steps have been retained, but a span saying that one request finished is not by itself proof of the result's source.

We separately score an \textbf{explicit answer} that names a known fill or relationship, and a correct \textbf{inference} from a documented mechanism and sufficiently complete observed history. The latter gets credit. For example, a complete one-fill lifecycle identifies the source of a later hit even without a maker field. A complete successful write history and known overwrite rule can also identify a hit. If the auditor sees only a later transaction, that additional information is not available. This is an audit handoff question, not a finding that a product's full mode fails. An exact producer reference in a later reply is useful only if its namespace is understood and refers to actual work. Our measurements use a documented scope and independently joined IDs rather than asserting global uniqueness.

The paper assumes honest implementations and observed metadata. We do not assess forged traces, untrusted applications that lie about their source, or attack resistance. No cross-principal permission decision is measured. An investigator could use these kinds of records to check which request or source merits review, but the study demonstrates evidence availability, not an unauthorized read or prevented policy violation.

\subsection{Outcome and comparison rules}

For each eligible query, we compare the answer with a separately recorded reference. An answer is exact, wrong, or unknown; we leave cases without a qualifying reference unscored for that field. A method that does not export an intended relationship is reported as such, not assumed to have given a wrong answer. For a recipient set, we distinguish exact agreement from missing or extra recipients. For physical capture, missing and extra are differences in counts or exact pairs as specified; ambiguous pairs stay separate from losses. A one-to-many identical filename/descriptor key cannot be resolved by ordering the traces.

Each experiment has its own booked unit. Runs in different tools do not count as repetitions of the same method. Within a run, several replies can share the same fill and are not independent samples. The cost units are also separate: canonical bytes of a specified metadata view and, for the retention comparison, whole gzip frames with identical settings. They do not estimate storage for a production deployment, physical network traffic, or runtime latency.

\section{Workloads and Independent Reference}

\subsection{Environment and study inventory}

We used private, disposable Linux guests with no guest network interface except loopback and no mounted host directories. The kernel is from a pinned CentOS Stream build. The apps used synthetic ordinary read-only inputs. Native tool arguments and known results were checked locally; no protocol payload, prompt, or file content was exported or retained in the analysis packet. The maintained download workflow writes and reuses its normal disposable artifact inside the guest. No live API was called. Where a kernel collector was used, we scoped it to a designated owned child and booked file events, with an independent scoped child \texttt{strace} reference. A successful collector startup alone was not a positive control: the original isolation qualification observed the selected process's successful \texttt{openat} and excluded a second process's same-file read. Some path and return-value filtering can happen before export rather than in the kernel.

Table~\ref{tab:designs} lists the study populations.

\begin{table*}[!ht]
\centering\small\setlength{\tabcolsep}{2.7pt}
\caption{The experiments answer different questions. Counts are retained per workload; these rows are not a pooled sample.}\label{tab:designs}
\begin{tabular}{p{.22\textwidth}p{.21\textwidth}p{.48\textwidth}}
\toprule
Workload & Units & Public mechanism and observation boundary \\
\midrule
Filesystem controls & 96 server runs; 30 staggered runs & Native TypeScript request and filesystem spans; separately scoped syscall reference \\
Original eBPF control & 1 server run, 20 selected opens & Tracee event capture; independent syscall pairs; authored timing diagnostics \\
Controlled shared-read starter & 1 run, 6 replies & Published filesystem app and p-memoize in an authored report façade \\
Wider export and origin pilot & 1 wide trace; 1 fresh origin run per arm & Released FastMCP/Logfire native metadata; independent follow-on storage witness \\
Repeated FastMCP origin & 5 fresh guests per arm & Stock proxy/cache; plain and supported producer metadata; independently witnessed cache generations \\
Controlled commit-order intervention & 4 guests, one per cell & Separate normal and inverted successful store schedules; stock cache under a test dispatch hold \\
Academic Tools sharing & 4 stdio runs, 24 successful replies & Published MCP application; two locked and two OTel; author mock-transport seam \\
Flowcept provenance & 18 interpreter slots & Released offline capture: 6 decorator, 6 explicit annotation, 6 witness-only; not MCP \\
Cromwell cache reuse & 4 Local workflow runs & Stock cache origin vs. opened snapshot and delivered inode; not MCP \\
\bottomrule
\end{tabular}
\end{table*}

We keep initial setup and verifier failures separate. A first FastMCP attempt with a relocated Python environment did not reach workload dispatch. A later request-ID tap incorrectly expected the normalized framework value to be an integer. The subsequent valid run reads the native dispatch boundary and verifies the wrapper against it. The first cache-origin images called an unsupported \texttt{MemoryStore.close()} in the study harness. The frozen repair removed that cleanup call on fresh guests without changing the released middleware or workload. Those failed images did not supply a tool outcome. In the Academic Tools export, the first offline checker expected a bare component name; the recorded feature name was \texttt{tool:download\_pdf@}. We corrected the scorer against the original receipt and kept the initial result. Neither decoding change counts as an additional run.

\subsection{Cold reads, delegation, and a controlled shared result}

The stock filesystem program was exercised over native stdio. The original single-server control uses the upstream TypeScript SDK source build with native request spans and published filesystem span instrumentation. Where identifiers are emitted as strings in a trace, the verifier still checks the original integer IDs on native transport. The previous npm release and the upstream source build are not treated as equivalent. An occurrence join uses server process and dispatch thread, booked pathname and returned descriptor, presenting a same-run one-to-one match. We use a timestamp difference only after matching to check agreement. Tracee and the independent tracer both supply syscall-entry clocks in guest epoch time; neither claims that clock proximity proves ownership. A first-line read can be distinguished from a whole-file read on one path by a witnessed positioned read on a live descriptor, without retaining its buffer. Identical opens without an independent discriminator remain unknown for ownership.

The controlled collaboration workflow uses an authored report façade, pinned upstream SDK and filesystem app, and unmodified \texttt{p-memoize} 8.0.0. Actual business receipts witness a single delegated read, two separate operations on one path, a second request joining the same still-pending promise during an actual downstream call, and a later resolved cache lookup. Typed request IDs, result checks and actual shared-work object selection are observed outside the trace. The decoder of the plain trace reads only native span ancestry. A separate view of the same capture includes application-added \texttt{consumer.delivery} links recorded at actual delivery; it is not an experiment disabling native propagation. Those links are declarations by the application, not inferred from the file open. The configured baseline receives credit for them.

\subsection{Repeated FastMCP cache-origin comparison}

We first qualified released Logfire in the author's native MCP topology with a numeric known-answer control. The actual intermediate send span exists. In this release the server span did not include a native request-ID attribute; matching uses its exact trace parent and the independently verified native receipt. A fresh stdio comparison then retained the wider native span metadata through the FastMCP proxy. The capture records span identity and structural metadata, not arbitrary attributes or payloads. Because the earlier custom export kept names that start with \texttt{tools/call}, it could retain both endpoints and drop the \texttt{MCP send tools/call read\_text\_file} node that joins them. We test that explanation on the same new export rather than retrospectively asserting which spans the old capture produced.

The producer test uses released FastMCP 4.0.11, Python MCP 2.3.0, and Logfire 6.0.1 in local-only mode. The two configurations use the same ordinary six-call workload and released proxy, cache and filesystem logic. In plain mode the application does not supply our origin field. In configured mode an application middleware uses the published \texttt{ToolResult.meta} interface to attach a scoped producer token after independently successful downstream execution and before caching. The proxy and cache store, pass and restore metadata using their released code. The change does not alter result content, lookup key, expiry or schedule. A distinct native correlation across all tool boundaries is required before saying a fill belongs to a caller. Because a unique output field is provided by the application, this is not an automatically inferred FastMCP origin feature.

The witness uses the documented \texttt{cache\_storage} interface. It forwards the released memory store operations and observes the actual successful commit and the exact creation representation of the entry returned by a successful hit. The backend serializes values, so a Python object identifier after fetching is not a stable witness. Before dispatch we verify two ordinary puts and gets with equal values on a separate store, including exact round-trip creation stamps, distinct committed stamps, and successful replacement. A whole identity comprises collection, hashed key and exact native committed creation representation, observed both at write and read. A stamp by itself is not a clock join; a collision fails origin qualification, and an unsuccessful store does not become a fill. The witness does not read result content at these hooks. We bind the independently observed real writer to its typed outer request and actual downstream execution. If an identical-path kernel open cannot be independently assigned to a particular cold call, its owner remains unknown even when the cache fill's stored identity is known.

The ten-run replication used five booked blocks, each with both modes in separate fresh guests. Arm order and requested submit order of the two cold calls vary across blocks. We did not delay the server to force a particular winner or rerun to reject a natural early hit. Each guest undertakes a delegated call, a pair of concurrent requests for the same immutable input, a later hit after both complete, and a cold/late control with one prior fill. A true competing-fill case requires both cold lookups and both actual downstream sends before the first child reply, not just simultaneous client sends. We separately measure handler overlap and independently witnessed descriptor overlap. We do not transfer the independent immutable-version result from the adjacent workflow to these same-path fills.

The later-only reader sees the actual successful typed transaction, a verified digest and any supported producer field. It does not see other transactions, gold, request order or a cache history. The history reader instead gets the complete ordered successful commit list for the lookup and the documented overwrite rule. It does not get the actual returned generation stamp. This makes it possible to benefit from past writes without circularly reading the answer. We report the unique-fill controls and competing fills separately, as well as the counterbalanced actual send order.

\subsection{Native sharing and reuse in Academic Tools MCP}

We tested the unchanged Academic Tools source at revision \texttt{cf0af999} (\texttt{2026.11.21}). The authors explicitly implement same-key single-flight for requests that miss the cache. A pending caller waits on the leader's existing Future rather than running the factory again. This is a maintained MCP implementation of the sharing pattern, not our earlier façade. We first ran four unchanged selected author tests under the pinned pytest environment, including the shared-fetch control and the persisted-hit control. An earlier offline admission check ran those exact test bodies through a small harness pending staged dependencies; it is not additional test coverage or a full pytest run.

The actual experiment runs \texttt{download\_pdf} over native stdio with the locked FastMCP 3.2.0, MCP 1.27.0 and HTTPX 0.28.1. Two repetitions use the author lock as is, and two retain the same application stack under documented native FastMCP tracing with a prequalified OpenTelemetry SDK/API overlay. In both cases a test fixture uses the author's no-socket \texttt{httpx.MockTransport} seam at the provider client. The app, cache and tool code remain unchanged. This demonstrates behavior on the native MCP path with synthetic upstream responses, not a live HTTP deployment. The fixture holds the first successful response until an independent observer witnesses a second caller joining the existing Future. Thus the measured scenario supplies the ordinary expected interleaving; it is not a measurement of how often it occurs.

\begin{figure*}[!ht]
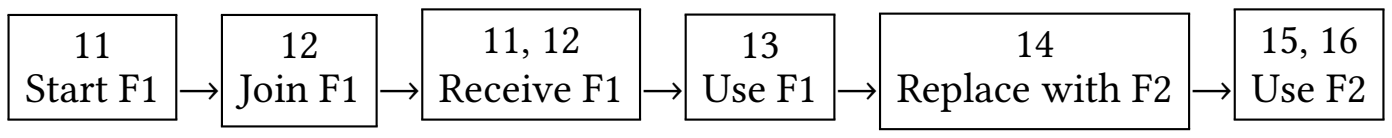
\centering\small
\fbox{\shortstack{11\\Start F1}}\(\to\)\fbox{\shortstack{12\\Join F1}}\(\to\)\fbox{\shortstack{11, 12\\Receive F1}}\(\to\)\fbox{\shortstack{13\\Use F1}}\(\to\)\fbox{\shortstack{14\\Replace with F2}}\(\to\)\fbox{\shortstack{15, 16\\Use F2}}
\caption{Observed Academic Tools schedule in each of four runs. F1 and F2 denote independently witnessed fills, not fields emitted by the tool. Call 16 ran in the restarted server. Both fills returned identical synthetic bytes.}\label{fig:timeline}\end{figure*}

The observed run schedule appears in Figure~\ref{fig:timeline}.

Each run has six booked successful tool calls. The first pair shares one pending operation. One later request uses the first artifact. A documented forced refresh produces a distinct second artifact with identical synthetic bytes, followed by a later hit. A fresh server then uses the same guest-private cache and serves another hit without another upstream fetch. The independent witness records actual factory start, pending object selection, fresh successful commit, reader file-descriptor metadata and native deliveries. It does not rely on the \texttt{cached} flag, aggregate HTTP calls or telemetry. Equality of the read FD identity with the actual landed artifact identity establishes which stored file was used. Its exact results are only accessible to the scorer. The supported debug counters and native reply fields remain visible to the application-record comparator. The wide trace contains all selected tool span metadata, with the request roots identified by verified W3C carriers. We do not count a missing role as a wrong native request correlation.

\subsection{Adjacent provenance solutions and other controls}

Flowcept and Cromwell answer origin questions in their intended boundaries. The Flowcept release was first qualified with the unmodified author offline example and a numeric control for the actual \texttt{agent\_flowcept\_task} API. The substantive local Python comparison implements a read-only memoizer with a real Future. Separate interpreters run repeated unique-fill, shared-pending and ordinary refill schedules. The released decorators record the stock process-local identity of the same Future at production and use. An explicit view uses the public \texttt{FlowceptTask} API and an application annotation for the producer and recipient role. The Flowcept-free witness checks actual object selection, successful delivery and \texttt{fstat} against the independently declared immutable opened file. Another six observer-only slots check the workload without those annotations. This is not the published cloud workflow, a stock MCP cache, or a demonstration of object identity across processes.

The released Cromwell 92 comparison uses its Local CLI backend, embedded file database and supported hard-link result duplication. We run two cold fills from distinct immutable equal-byte inputs and two hits, one with one eligible fill and one after two fills. The \texttt{callCaching.result} metadata is checked against the independently observed exact delivered inode and designated source open. Source version is independently mapped from the actual cold task that the metadata names; it is not a field that Cromwell's origin string itself asserts. No producer marker is added to result bytes in these adjacent tests. An existing cache-origin facility that answers correctly is a positive result, not a systems failure simply because the mechanism is outside MCP.

\section{Results}

\subsection{Existing tracing explains ordinary delegation}

In the original filesystem control, 96 fresh server runs produced 192 requests and 384 selected opens: 352 had independently known owners and 32 remained unresolved. There were 64 verified overlapping pairs, split evenly between context settings. The context-enabled overlapping cohort contained 96 opens with known owners; native tracing named all 96. The corresponding context-off diagnostic left its 96 unassigned. On the same 96 context-enabled opens, the sole-window rule abstained on all, and latest-start assigned 48 correctly and 48 incorrectly. The balanced workload explains that split, so it is not a deployment error rate. Neither the context-off arm nor the timing rules are principal product comparators. The upstream source-build SDK is distinct from the installed release.

The wider FastMCP/Logfire export recovered exact initiating parent paths for both uniquely checkable delegated opens. Reapplying the previous span-name rule to this same capture made both paths untraceable because it removed an actual \texttt{MCP send} intermediate, not because the proxy failed to propagate context. We do not claim the earlier archived run contained unrecorded spans. The same-capture replay holds the actual native export fixed and changes only the record sent to the audit decoder. The controlled shared-read workflow also found the executing call and initiating path for all four selected opens using the enabled native trace. Neither one initiator nor one trace path identifies a complete recipient set.

The earlier staggered-start study had 30 independent completed runs and 222 descriptor generations, separate from the repeated cache comparison. The 36 asynchronous callback spans at a partial request-window boundary were attributable by native context when both local timing diagnostics abstained. These callback spans were not extra syscall events. In the separate MotherDuck study, an authored thread-aware adapter with actual native FastMCP context correctly linked all 12 selected overlapping opens in the telemetry-on arm; ignoring thread identity left those 12 unassigned. This is evidence about a distinct worker model and supported native context, not replication of coalescing.

The original isolated Tracee pilot matched all 20 selected opens with independent same-run records. For ten known openings from two overlapping request pairs, a rule choosing one certain window left all ten unassigned. A latest-start rule correctly assigned four, assigned one incorrectly, and left five unassigned. For serial opens, both rules left nine of ten unassigned; four of eight request windows had no safe interior under the declared margin. The timing diagnostic uses 5 ms of margin around client bounds, not an estimated hardware accuracy or a stock Tracee classifier. These controls show why we use actual typed IDs and independent joins for the main study rather than assigning work based on overlap alone.

\subsection{The same replies can conceal different work}

In the starter controlled coalescer and the earlier published FastMCP proxy run, a deliberately bounded reply-only projection has three successful replies, their typed IDs normalized to positions, and equal verified result digests. These exact projected records match, but the independent repeated-target observations are one open versus two. The normalization intentionally excludes the tool name, timing, arguments and most reply metadata. It is an existence example for those fields, not a claim that the full stock logs are identical. The later reply in each original run was a cache hit; the two preceding requests used one shared pending operation in the first workflow and two independent operations in the second.

The stronger question is what happens without constructing that old equality by deleting relevant information. The main comparisons use the released ordinary proxy/cache and the maintained Academic Tools application, give native tracing its complete scoped structural export, and give available producer fields or legitimate history their own scores. We use the projected equality only as motivation. There is no contradiction between “this reply-only record does not imply the producer” and “another observer can correctly infer it with complete history.”

\subsection{Later FastMCP replies: records versus history}

All ten booked guest runs qualified, five per configuration. The 60 successful outer replies correspond to 40 actual fills and 20 independently known later hits. The cold pair overlapped at the handler boundary in each run. Both calls missed and both downstream sends preceded the first reply. Each cold pair made two separate operations; there was no evidence of coalescing in these FastMCP runs. Independent live descriptor overlap was verified in just one of the ten cold pairs. Tracee and the independent syscall reference each observed 40 selected opens. The fixed join paired 22 exactly; the remaining 18 shared a recycled descriptor key and stayed ambiguous. Neither count implies an individual owner for the identical cold opens. None of the 20 successful later hits caused a new child request. Those fills are independently attributed at the storage and downstream RPC boundary, not by assuming any ambiguous open pair was exact.

Table~\ref{tab:origin} compares what the two record views can establish.

\begin{table*}[!ht]
\centering\small\setlength{\tabcolsep}{2.7pt}
\caption{FastMCP fill attribution, exact / unknown. Each column has one successful later hit in each of five fresh guest runs. No wrong fill was observed in an eligible view.}\label{tab:origin}
\begin{tabular}{p{.23\textwidth}p{.15\textwidth}p{.15\textwidth}p{.18\textwidth}p{.18\textwidth}}
\toprule
Record & Plain, two fills & Plain, one fill & Configured, two fills & Configured, one fill \\
\midrule
Later transaction only & 0 / 5 & 0 / 5 & 5 / 0 & 5 / 0 \\
Complete write history & 5 / 0 & 5 / 0 & 5 / 0 & 5 / 0 \\
\bottomrule
\end{tabular}
\end{table*}

A complete successful write history recovered all ten later origins in each configuration, even when the plain reply carried no origin field. This requires past records and the overwrite rule; it does not require a cooperating producer that emits an explicit reference. A reader with the later transaction alone did not have that history. In this view, all ten plain results left the producer unknown. The configured result reference survived the released cache path and named the independently checked fill on all ten hits. Across the planned runs, corresponding reply-content digests matched and both configurations produced the same counts of completed fills and later hits. Both arms used the same frozen TTL and logical-key mechanism in source. We did not establish scheduling or latency equivalence. In the competing-fill stratum, varying send order changed which booked caller supplied the hit. But all observed winners were last submitted; the experiment did not generate a submit-versus-commit inversion. We therefore do not claim that a last-submitted heuristic failed here or that it is generally correct. Our later-only reader gets neither the candidate fill list nor their order; it cannot get this result by using a history it never received. The one-fill controls also give credit to the unique-prior-fill inference.

This is a positive result for the supported FastMCP mechanisms, with a boundary a user has to choose. With the producer reference, the later reply carries that execution's identifier even when earlier spans are not supplied. With complete history, a decoder can obtain the answer separately under the tested overwrite semantics. The label does not claim the tool opened a file again or that the source data were a particular immutable snapshot in the same-path FastMCP case. An investigator can check the exact fill without making that extra claim. No incorrect labels were observed in the two eligible positive views for these runs.

\subsection{A controlled disagreement between submission and commit order}

A separate four-run, two-by-two order intervention tests an assumption that happened to hold in the ten-run replication. Each configuration ran one normal and one inverted case. Both native requests missed before the first fill committed. A test fixture delayed one ordinary downstream read until the other had committed. It did not change the released lookup or commit implementation, tool inputs, or returned content. It did impose the read dispatch order, so the test does not measure how often the orders diverge. The cold handlers overlapped, but we did not observe descriptor overlap here.

Table~\ref{tab:inversion} reports the four separate guests.

\begin{table*}[!ht]
\centering\small\setlength{\tabcolsep}{2.7pt}
\caption{Controlled order intervention with one independent guest per row. The hold is imposed before downstream dispatch. Values are native request IDs local to each run.}\label{tab:inversion}
\begin{tabular}{p{.16\textwidth}p{.14\textwidth}p{.15\textwidth}p{.13\textwidth}p{.12\textwidth}p{.10\textwidth}p{.10\textwidth}}
\toprule
Arm and case & Submit order & Commit order & Actual origin & Last submit & History & Producer marker \\
\midrule
Plain, normal & 3 then 4 & 3 then 4 & 4 & exact & exact & unknown \\
Configured, inverse & 3 then 4 & 4 then 3 & 3 & wrong & exact & exact \\
Configured, normal & 3 then 4 & 3 then 4 & 4 & exact & exact & exact \\
Plain, inverse & 3 then 4 & 4 then 3 & 3 & wrong & exact & unknown \\
\bottomrule
\end{tabular}
\end{table*}

In both normal controls, the last-submitted request supplied the later result. In both inverted cases, the earlier request committed later and supplied the result. Choosing by submission order gave the wrong answer in both inversions. The complete successful commit history remained exact in all four, and the supported metadata remained exact in both configured cases. Both plain later transactions left the producer unknown. All four comparisons used actual stored-generation and delivery evidence. Tracee and the independent reference each counted sixteen selected opens across this separate experiment. Eight A/C occurrences paired exactly; eight B occurrences with reused descriptor keys remained ambiguous. The producer result refers to the independently identified downstream execution, not an assigned individual B syscall. This experiment provides a controlled counterexample to using submission order as a substitute for successful commit order.

\subsection{Academic Tools: sharing is not a later disk hit}

The measured distribution is shown in Table~\ref{tab:sharing}.

\begin{table*}[!ht]
\centering\small\setlength{\tabcolsep}{2.7pt}
\caption{Academic Tools records over four native stdio runs. Only two runs enabled OTel; their 12 scoped server spans matched their W3C roots. The roles were witnessed separately.}\label{tab:sharing}
\begin{tabular}{p{.26\textwidth}p{.15\textwidth}p{.18\textwidth}p{.31\textwidth}}
\toprule
Independently verified role & Deliveries, all runs & Stock cached flag & What this flag establishes \\
\midrule
Direct & 8 & false & Not a later disk hit \\
Pending & 4 & false & Not a later disk hit \\
Later & 12 & true & Completed artifact hit \\
\bottomrule
\end{tabular}
\end{table*}

All four native runs succeeded, for 24 successful tool replies. Independent evidence finds eight direct deliveries from two fills per run, four pending recipients from one shared fetch per run, and twelve later hits. The restarted server in each run selected the actual replacement file without an upstream request. The native \texttt{cached} flag was true for all twelve later hits and false for both direct and pending calls. It therefore answers “was the completed artifact served from disk?” in this workload, but false does not mean “this request initiated a fetch.” A reader that equates the six reply records in a run with six operations would be wrong: the native operator statistics report two HTTP calls, which agree with the independent upstream witness. The aggregate cache-hit counter is not a per-PDF hit witness. In the tested source, the metadata cache's successful \texttt{get} increments \texttt{cache\_hits}, while the file-download protocol can return an artifact through its own disk-hit path. The native operator counter was zero in these runs, while the tool reported three persisted hits per run. This is a difference in the measured boundaries, not three failed reads.

The complete native OTel export associated all 12 traced download server spans with their W3C client requests in the two configured runs. In this export it did not include a factory span or links assigning the one shared fill to the two recipients. That leaves the exact typed initiating caller of the shared fill unresolved from these fields alone; it is not a lost root trace. With a complete known refresh sequence and one successful replacement, an investigator can infer the producer for the refresh and both later uses of that replacement. With the initial shared group, the known schedule and counters can establish the group and number of fetches, but do not name which of the two admitted caller IDs initiated the fill. We do not infer the leader from send order or let the independent pending-work witness leak into the scored view. These observations test the shipped coalescing/cache workflow in a controlled environment. They do not preclude additional supported HTTP or application instrumentation from providing richer lineage.

\subsection{Existing input and output provenance can solve the question}

Flowcept's released decorator and metadata capture recovered exact producer, snapshot and recipient role on all 16 independently observed deliveries in its six local instrumented slots. The separate explicit \texttt{FlowceptTask} configuration also recovered all 16 in another six slots. The stock process-local representation of the Future connected producer output to recipient input in the first mode. Complete observed lifecycle also sufficed in that deterministic workflow, without that identity field. The exact observer verifies the actual Future and opened source descriptor. Neither answer depends on equal text. The explicit configuration names a producer separately from request ancestry. Its annotated receipt represents completed delivery, not a measurement of the time spent waiting. Neither mode establishes stable process-object identity across serialization, restarts, reallocation or hosts.

Released Cromwell named the correct original workflow, call and shard for both later hits in its four-run Local comparison. There were two independently observed cold reads of different immutable versions with equal output digests, and the actual delivered inode identified the corresponding fill at both hits. The returned output did not include a producer ID. Native workflow metadata did, and both matched the independent output transfer evidence. This directly rejects a broad claim that existing systems cannot explain cache origin when bytes are equal. It is a separately supported workflow, not an MCP score or a claim that Cromwell observes pending joins.

\section{What It Costs to Keep the Relevant Evidence}

\subsection{Delegation paths under record selection}

We derive three views from each of the ten sealed replication captures. The wide view retains the structural metadata of all exported spans. The name view retains the earlier name-based selection. The closure view starts from the same names and adds every exported ancestor, regardless of the scored queries. An absent node in the native export cannot be restored by this operation. A separate decoder checks the entire recorded path for each independently qualified unique open. We use only the two unique A/C observations per run; we do not count the identical B opens as additional independent answers. The paired comparisons apply to the same already captured events, not separate runtime trials.

Table~\ref{tab:retention} reports the size of each view and the number of paths it preserves.

\begin{table*}[!ht]
\centering\small\setlength{\tabcolsep}{2.7pt}
\caption{Paired same-capture scope. Each arm has five runs and two independently verifiable initiating paths per run. Bytes are whole gzip frames for each specified structural metadata schema.}\label{tab:retention}
\begin{tabular}{p{.14\textwidth}p{.21\textwidth}p{.14\textwidth}p{.15\textwidth}p{.17\textwidth}p{.12\textwidth}}
\toprule
Arm & View & Spans per run & Median gzip bytes & Gzip range & Paths retained \\
\midrule
Plain & Wide & 38 & 1583 & 1571 to 1588 & 10 / 10 \\
Plain & Name & 24 & 1101 & 1092 to 1106 & 0 / 10 \\
Plain & Ancestor closure & 28 & 1187 & 1176 to 1190 & 10 / 10 \\
Configured & Wide & 38 & 1584 & 1581 to 1589 & 10 / 10 \\
Configured & Name & 24 & 1101 & 1094 to 1106 & 0 / 10 \\
Configured & Ancestor closure & 28 & 1188 & 1178 to 1191 & 10 / 10 \\
\bottomrule
\end{tabular}
\end{table*}

The name rule suppressed the required intermediate node in every eligible case. Retaining the ancestors restored the full path for both independently checked operations in all ten runs. The result illustrates how one can preserve particular audit answers with a smaller record than the wider view. On the tested schema, the median of the paired per-run gzip-frame differences between ancestor closure and name selection was 85 bytes in each arm; it is not the difference of the two medians in the table. Compared with the wide metadata view, closure retained 28 of 38 spans per run, and its measured frames were smaller in every paired comparison. This is an authored offline record-selection rule and a measured trade-off on these captures, not a claim of an optimal subset, a mechanism for recovering unexported events, or a vendor bug. We name the transport and export so a missing intermediate can be reproduced rather than attributed to the implementation by assumption.

\subsection{Later-transaction records and costs of other views}

In the fixed canonical later-transaction JSON schema, the producer field changed a plain hit record from 162 to 166 bytes on the measured inputs; the schema includes a null field in the plain view. The numbers are for the study's records, not the bytes sent by the application's full JSON-RPC response. The per-run ordered commit projection contains an array of four successful writes, each with its cache key digest and scoped producer reference. It occupies 381 bytes of UTF-8 JSON with sorted object keys, no extra whitespace, and no trailing newline. The per-hit history reader additionally requires a lookup-key selector and reads only the writes up to that lookup. Its input measures 371 bytes for the two-fill case and 466 for the one-fill control, which occurs later in the schedule; these inputs include the selector but omit subsequent writes. These records do not answer identical sets of questions. We do not conclude that an added token is a storage substitute for a complete trace or commit history. In the adjacent Flowcept runs, the role-relevant projections totaled 6,934 bytes across six automatic decorator slots and 8,070 across six explicitly annotated slots. Those sizes are not native buffer sizes and must not be compared as a compression ranking against the FastMCP metadata.

Choosing what to keep should follow the question. To name a delegation path, retain its structural ancestors; record names alone can keep the endpoints without the relation. To identify one cached fill from a later transaction, retain a supported result reference along with its identity scope, or keep the complete successful history and the policy needed to interpret it. To enumerate everyone who received shared work, retain delivery evidence or prove it from a correctly scoped lifecycle; a trace of the initiator alone cannot enumerate recipients. We make no claim about the added latency of any of these choices. Startup and recording effects were not independently controlled for that purpose.

\subsection{Which records support which decision?}

Table~\ref{tab:decisions} summarizes the evidence an operator can use for each decision.

\begin{table*}[!ht]
\centering\small\setlength{\tabcolsep}{2.7pt}
\caption{Decision-oriented summary of separate evidence boundaries. This table does not add observations or pool populations.}\label{tab:decisions}
\begin{tabular}{p{.25\textwidth}p{.28\textwidth}p{.38\textwidth}}
\toprule
Audit decision & Scored evidence & Outcome and boundary \\
\midrule
Which request started a delegated open? & Wide native parent chains; independently matched A/C opens & 20 of 20 paths retained in ten runs; name rule keeps none; closure keeps all \\
Which earlier execution supplied a later reply? & FastMCP reply or complete successful commit history & Plain 10 unknown; configured 10 exact. History exact in both arms (10 hits each) \\
Is submission order a substitute for write history? & Controlled same-key two-miss intervention & Last submitted wrong in both inversion runs; last successful commit exact in all four \\
Who received the shared result? & Actual delivery links in controlled starter; Academic Tools reply and native trace & Authored links recover the tested roles. Academic Tools flag marks 12 completed hits; four pending replies have the same flag as direct replies \\
Which immutable version was used? & Cromwell earlier-fill reference and independent opened snapshot & Both later hits link to verified fills; this distinct-version comparison is not MCP \\
\bottomrule
\end{tabular}
\end{table*}

An operator who wants to review the request that supplied a cached report can follow the recorded producer to the originating execution, but only with the namespace and the means to locate that execution. An isolated later record can carry a correctly scoped token even after the earlier record was discarded; it cannot restore the discarded record. The two are separate retention decisions. When the issue concerns a specific immutable input rather than the cache entry, the operator also needs evidence linking the named execution to the version actually read. The tested Cromwell workflow supplies that join with an independently checked source-open witness; the repeated MCP cache comparison did not distinguish source versions.

A query for all recipients has a different starting point. It must find an actual successful delivery per caller, including followers who joined pending work and later callers who reused it. In the controlled starter, application-added delivery links recovered the recipient sets of the shared fill, including the still-pending join and later hit. In Academic Tools, the stock reply flag did not distinguish the follower from the initiator. The complete refresh history supports inferences for the replacement, but before that replacement it narrows the initial producer only to the shared pair. We do not infer a recipient solely from a scheduled call or count one twice because it appears in both a trace and a reply record.

\section{Limitations}

The workloads cover ordinary read-only operations, not a random sample of production agents. The ten repeated runs are one FastMCP configuration pair with counterbalanced order on one workload. The published Academic Tools application is unchanged, but its upstream is the authors' synthetic fixture seam, and a controlled event enforces actual overlap. The pending result does not estimate occurrence frequency, and we do not assert a failure of all possible FastMCP integrations. The earlier controlled façade is authored. The Flowcept and Cromwell controls are not MCP runs. We never pool their denominators. A server span counts as useful evidence even when it does not contain a file-open owner or a cache-origin edge.

Coincidence of physical and logical event labels is a genuine limit of the reference. When identical operations reused a descriptor, the join preserves multiplicity and does not pretend each event has an independent owner. Even an exact event pair can have an unknown request if the reference cannot distinguish identical operands. The cache producer witness uses a separate actual store generation and therefore can answer a different question. For the repeated FastMCP trial, both competing fills read the same immutable file; distinct executed snapshots with equal result bytes were observed only in the adjacent systems. A future same-transport version comparison would need actual source identity independent of equal bytes and the log's claimed version. We did not estimate how often submission and commit order diverge in normal use. We did not evaluate eviction, runtime overhead, consumer inference across every protocol hop, coverage of arbitrary kernel operations, or trust under malicious telemetry.

\section{Conclusion}

A successful tool reply does not establish that a new read took place. In the tested workloads, existing traces identified delegation when the necessary spans were retained. A cache flag distinguished later hits but did not tell which caller started shared work. A complete write history identified the tested cache fills, and the released cache preserved an application-supplied producer reference.

An audit workspace should be explicit about the question it can answer. If it only has reply records, it can record which requests succeeded and what results they agreed on. If it has scoped OS records, it can count admitted physical work. If it has verified request ancestry, it can often name who started that work. An operator who needs to know who received one shared result, or which earlier execution a cached result came from, should retain those relationships at their point of observation. Useful existing mechanisms already do this when configured or instrumented appropriately. The new evidence shows a boundary and trade-off in the tested recorder configurations, not a new protocol primitive or a claim that observability systems cannot work.

\clearpage
\appendix
\section{Reconstructing an Audit Answer}

\subsection{Read one case from request to receipt}

Consider the two competing FastMCP requests, B0 and B1, and the later request BL. The independent ledger starts with each typed client transaction and verifies the same request at the server's native ingress. Its wrapper check confirms the expected canonical integer rendering; that string is never the sole cross-hop join. Each cold caller has a separate downstream send and successful reply. The store witness records the committed collection, key digest and exact creation representation for each stored entry. When BL receives a later reply, the witness records which stored generation was actually fetched and checks that the successful reply did not start a new downstream request. This chain is the reference. Neither a parent span nor a producer ID from the returned metadata is used to establish it.

The reply reader follows a different path. It checks the typed later transaction and reads the supported origin metadata if present. When present, the token identifies one of the known writers within the run's scope, not a descriptor or globally unique object. A separate history reader sees the same lookup with the successful ordered commits; it selects the last recorded successful store for the exact key under the released overwrite policy. This reader does not see the returned creation representation. The scorer compares either answer with the same qualified reference. The later-only reader does not get the list of candidate writers. These separations explain why a history view can work even when the same run's later reply is silent.

The Academic Tools case differs. The stock flag tells the auditor whether the operation found a complete artifact on disk. During the first pair both callers return \texttt{cached=false}, but the independent receipt shows exactly one pending operation and two different native replies. After forced refresh, the receipt of the actual opened disk entry, not the filename alone, identifies the replacement. The restarted process observes the same persisted artifact without a new fetch. A decoder with the complete observed refresh schedule can correctly link the replacement's later uses. The same decoder does not thereby learn which typed caller owned the original in-flight work. The field meanings differ because the workflow boundaries differ.

\subsection{Reconstruction and failure handling}

The review archive separates experiment strata. The original single-server checks regenerate the overlap, timing and capture controls. The baseline evidence contains the paired FastMCP reproduction, a parent-side independent score, and the retention projections. The Academic Tools projection carries each role, the actual cached flag, and whether the recorded native server span joins its request root. It preserves the locked and OTel configurations separately. Adjacent Flowcept and Cromwell projections carry their own case IDs and scopes. The renderer generates the study inventory and result tables only after the evidence checks reconcile their denominators.

The open reference uses actual operation keys, not predicted ownership. If an observer file record and an independent syscall record each have the same repeated key, count the multiplicity but do not claim that every observed row has a known partner. If one joined open still has more than one admissible originating request, its owner remains unknown. Similarly, an uncommitted cache-write attempt is not a fill, and a returned generation that cannot be uniquely joined is not a reference label for scoring. The clock comparison is a check on a completed exact join, not a way to assign repeated keys. These rules keep uncertain evidence visible rather than adding convenient negative or positive outcomes.

Original captures and exact source pins stay under seal. The private packet does not let a reader verify that a fresh native run would produce the same schedule. It does let a reader verify the reported projection and arithmetic, distinguish first failures from valid cases, and build exactly the revised document that was sent for review. Local raw-to-result checks were performed independently before constructing the packet. This distinction matters because a correct table does not prove that the capture instrument was valid.
\end{document}